\documentclass[twocolumn, 10pt]{IEEEtran} 
\usepackage{xcolor}
\usepackage{graphicx}
\usepackage{algpseudocode}
\usepackage{algorithm}
\usepackage{tikz}
\usepackage{amsmath}
\usepackage{tikz}
\usetikzlibrary{
    shapes.geometric,
    arrows.meta,
    positioning,
    calc
}
\usepackage{amsfonts}
\usepackage{amssymb}
\usepackage{setspace}
\algrenewcommand\algorithmicindent{1.2em}

\begin{document}

\title{Binary Attention: Towards Computationally Efficient Large Language Models}
\author{Vibhuti Kumari\\ [0.5\baselineskip] Independent Researcher \\[0.5\baselineskip] vibhuroy9711@gmail.com \\[0.5\baselineskip] ORCID id:0000-0002-6052-1962 }
\date{}
\maketitle
\bibliographystyle{plain}

\begin {abstract}
  Self-attention is the core mechanism of the Transformer architecture, upon which most modern Large Language Models (LLMs) are built. However, standard self-attention exhibits high time and memory complexity, particularly for long input sequences.  Pairwise dot-product computations between Query and Key vectors primarily determine the time complexity of standard self-attention. These computations capture the relationships between tokens in an input sequence. My research is based on the hypothesis that every token may not need to interact with every other token in the input sequence. By reducing token-to-token interactions, my primary research objective is to reduce the time complexity of self-attention while maintaining and potentially enhancing overall model performance. I
propose a simple and flexible attention mechanism, termed Binary Attention, inspired by binary search. Unlike conventional self-attention, in which every token computes attention scores against all other tokens in the input sequence, my proposed approach progressively narrows the search space through selective contextual evaluation. By progressively reducing the search space at each iteration, I aim to eliminate exhaustive Query–Key comparisons and reduce the computational requirements of conventional self-attention. The proposed Binary Attention mechanism is designed to reduce both time and space complexity from $O(n\sp{2})$ to $O(n \times \log n)$, while preserving contextual representations and minimizing potential performance degradation.
\end{abstract}

\section{Introduction}
Large Language Models (LLMs) have achieved significant breakthroughs in Natural Language Processing (NLP), demonstrating strong performance in tasks such as text classification, summarization, and information retrieval etc.. However, several important challenges remain unresolved, particularly in machine translation, where generating high-quality translations that preserve both semantic meaning and syntactic structure remains difficult.

As we know, LLMs are data-hungry models \cite{kaplan2020scaling}. Kaplan et al. \cite{kaplan2020scaling} demonstrated that language model performance follows predictable scaling laws with respect to model size, dataset size, and computational resources. Increasing model parameters and training data can improve performance, but it also increases computational requirements. These factors are closely interconnected, making efficient model development a significant research challenge.

However, research should not focus exclusively on scaling model parameters, datasets, and computational resources. The fundamental principle of “garbage in, garbage out” suggests that model performance also depends heavily on the quality of the training data. Even a highly sophisticated model may struggle to produce reliable outputs when trained on noisy, inaccurate, or poorly structured data. Therefore, an important question arises: How can we generate high-quality training data that improves model performance while reducing dependence on massive datasets and computational resources?

To address this challenge, masked language models (MLMs), including  MultilingualModernBERT \cite{2025mmbert}, and XLM-R \cite{2019unsupervised} etc., have been developed and widely used for contextual representation learning and data augmentation. Nevertheless, these models have limitations. Large-scale pretraining requires substantial computational resources and extended training time, while generating consistently high-quality data remains challenging. Identifying semantically and syntactically appropriate sentences within existing corpora is also difficult, particularly when the available data contain noise or limited linguistic diversity.
My proposed Binary Attention mechanism has potential applications beyond conventional Transformer architectures, particularly in Mixture-of-Experts (MoE) architectures \cite{shazeer2017outrageously}. In MoE, the primary objective is to reduce computational costs by selectively activating a subset of available experts rather than activating the entire network for every input token. Each expert may consist of a Feed-Forward Network (FFN), a self-attention module, or another specialized neural network component. Therefore, reducing the computational complexity of individual experts could further improve the overall computational efficiency of MoE architectures.

My approach focuses on reducing the time and space complexity of the underlying self-attention mechanism. By incorporating Binary Attention into self-attention-based experts, I aim to reduce the computational overhead associated with individual experts, potentially enabling more efficient MoE architectures with improved computational performance.

Furthermore, existing approaches such as FlashAttention \cite{dao2022flashattention} have demonstrated significant improvements in attention computation, particularly in reducing memory-access overhead and optimizing GPU memory utilization through efficient data movement between High-Bandwidth Memory (HBM) and on-chip Static Random-Access Memory (SRAM). However, my research focuses on a different aspect of the problem: reducing the computational and memory requirements associated with the Query–Key interaction itself.

In conventional self-attention, the dot product between the Query and Key matrices generates an attention score matrix of size $(n^{\mathsf{2}})$, where $(n)$ represents the input sequence length. Consequently, the quadratic growth of this interaction becomes a major computational and memory bottleneck, particularly for long input sequences.
My primary research objective is to address this computational bottleneck $(n^{\mathsf{2}})$ through a binary-search-inspired attention mechanism. Rather than computing exhaustive Query–Key interactions, Binary Attention progressively narrows the contextual search space by selectively evaluating relevant portions of the input sequence. This approach aims to reduce both the time and space complexity of self-attention, potentially making it more suitable for computationally intensive architectures, including large language models and Mixture-of-Experts networks.
Ultimately, I aim to establish that reducing the computational and memory complexity of individual attention modules can contribute to improving the overall efficiency of large-scale neural architectures while maintaining their representational quality and predictive performance.

FlashAttention \cite{dao2022flashattention} reduces HBM access and intermediate-memory requirements through IO-aware computation. It does not change the standard quadratic asymptotic arithmetic complexity of exact attention.\\
Binary Attention: Targets the number of Query–Key interactions themselves, to reduce both computational and memory complexity.\\
MoE integration \cite{shazeer2017outrageously}: Can potentially reduce the cost of attention-based experts, although the overall MoE efficiency will also depend on expert routing, activation patterns, and communication overhead.\\
Also, Schwartz et al. \cite{schwartz2020green} argue that research community needs to be made aware of the importance of prioritizing computational efficiency over accuracy alone. One of the key reasons behind this perspective is the significant carbon footprint generated during the training and deployment of several models.\\
My perspective is that solving these challenges requires investigating their underlying causes rather than addressing only their surface-level symptoms. Instead of relying exclusively on larger datasets and more parameters, we should examine the fundamental mechanisms responsible for contextual representation and information processing within Transformer architectures.

Self-attention is a core component of the Transformer architecture because it enables tokens to capture contextual relationships with other tokens. Depending on the model architecture, attention operates within different information-flow constraints. For example, autoregressive models such as GPT use causal attention, which restricts each token to attending to preceding tokens, whereas bidirectional models such as BERT allow tokens to attend to other positions in both directions.
Our contribution to this paper is to propose a binary-search-inspired approach that reduces the time complexity of self-attention by avoiding the need for each token to interact with all other tokens through query–key dot products, while maintaining the model's performance and quality.

\subsection{Content and Organization}
\textbf{Section II: Motivation} – Presents the motivation behind the research and the need to reduce the time complexity of self-attention.
\textbf{Section III: Literature Survey} – Reviews existing approaches for reducing the time complexity of self-attention, examining the methods employed and their effects on model performance.
\textbf{Section IV: Problem Statement} – The Research problem section explains the problem being addressed, identifies the limitations of existing approaches, discusses the shortcomings of prior work, and highlights what makes the proposed approach distinctive and how it aims to overcome these limitations.
\textbf{Section V: Research Questions} – The Research Questions section presents the key questions that this study aims to investigate and answer in order to address the identified research problem and achieve the research objectives.
\textbf{Section VI: Proposed Method} – The Proposed Method section explains the proposed approach, describes how it works, outlines the expected outcomes of applying the method, and discusses whether it can validate the research hypothesis and achieve the intended research objectives.

\section{Motivation}

My primary research contribution is to reduce the time complexity of Transformer self-attention without compromising model quality.

Existing self-attention mechanisms allow each token to interact with every other token to capture contextual information. However, this all-to-all interaction increases computational costs, particularly for long sequences. Although capturing rich contextual information is important for understanding sentence meaning, it raises a fundamental question: Does every token need to interact with every other token to capture sufficient contextual information?

For example, consider the interaction between the tokens “is” and “the”. What useful contextual information does this interaction contribute to the model's understanding of the sentence? Although some token interactions are essential for understanding grammatical structure and semantic relationships, others may contribute relatively little. This motivates investigating whether unnecessary token interactions can be reduced without losing important contextual information.

In standard self-attention, the Query (Q), Key (K), and Value (V) matrices generally have dimensions $(n \times d)$, where (n) represents the sequence length and (d) represents the feature dimension. The attention score computation, $(QK^{\mathsf{T}})$, requires $O(n^{\mathsf{2}}d)$ operations, making the computational cost quadratic in sequence length when the feature dimension is treated as fixed.
Several existing approaches attempt to reduce this computational burden by restricting attention to selected token interactions, such as local-to-local interactions, sparse attention patterns, or interactions between relevant tokens. However, restricting token interactions may cause important contextual dependencies to be overlooked, potentially affecting model performance. These trade-offs motivate further investigation into attention mechanisms that reduce computational costs while preserving model quality.

FlashAttention \cite{dao2022flashattention} has made significant advances in improving memory efficiency through an IO-aware attention computation strategy. However, it does not eliminate the quadratic arithmetic complexity of standard exact self-attention. Therefore, reducing the computational time complexity remains an important research direction.

\section{Literature Survey}

Wang et al. \cite{wang2020linformer} introduced Linformer by exploiting the low-rank structure of the self-attention matrix. Their approach uses sequence-wise projections to approximate standard self-attention, reducing its time and space complexity from quadratic $O(n^2)$ to linear $O(n)$ with respect to the sequence length.

Kitaev et al. \cite{kitaev2020reformer} proposed two methods to enhance Transformer efficiency. The first replaces conventional dot-product attention with a locality-sensitive hashing (LSH)-based mechanism, reducing its computational complexity from \(O(L^{\mathsf{2}})\) to \(O(L\log L)\), where $L$ denotes the input sequence length.

Zhai et al. \cite{zhai2026exclusive} proposed Exclusive Self-Attention (XSA), a modified version of conventional self-attention designed to enhance sequence modeling in Transformers. The method restricts attention to information orthogonal to each token’s value vector, thereby reducing the influence of information associated with the token’s own position and promoting richer contextual representations. Experiments on standard language modeling benchmarks demonstrate that XSA consistently outperforms conventional self-attention across different model scales, including models with up to 2.7 billion parameters, with more pronounced improvements observed for longer sequences.

Sun et al. \cite{sun2025efficient} highlighted that the quadratic computational and memory costs of self-attention pose a major challenge for processing long sequences efficiently. To overcome this limitation, existing studies have explored two major approaches to efficient attention. Linear attention methods reduce complexity by employing kernel-based approximations, recurrent computations, or fast-weight mechanisms, thereby lowering computational costs and improving scalability. In contrast, sparse attention methods restrict attention operations to selected token groups using predefined patterns, block-based structures, or clustering-based approaches, aiming to reduce resource requirements while retaining relevant contextual information. This survey systematically reviews these methods, covering both algorithmic advances and hardware-related optimizations. It also examines how efficient attention mechanisms are integrated into large-scale pretrained language models, including models that rely exclusively on efficient attention and hybrid architectures that combine local and global attention.

Tay et al. \cite{tay2022efficient} have demonstrated the effectiveness of Transformer architectures across diverse fields, including natural language processing, computer vision, and reinforcement learning. In NLP, Transformers have become a core component of modern deep learning systems. To address the limitations of the original architecture, numerous variants, such as Reformer, Linformer, Performer, and Longformer, have been developed, with many focusing on reducing computational costs and memory requirements. This review systematically examines a broad range of these Transformer variants, organizing existing research and highlighting their architectural innovations and efficiency improvements across different application domains.

Rabe et al. \cite{rabe2021self} introduced a memory-efficient attention algorithm that maintains constant memory usage with respect to sequence length, along with an extended self-attention method whose memory requirement grows logarithmically with sequence length. Unlike conventional implementations that typically require $O(n^2)$ memory, these approaches reduce memory consumption while retaining quadratic time complexity. Since device memory often limits the processing of long sequences on modern accelerators, these improvements enable Transformers to handle longer inputs within available hardware resources.

Saha et al. \cite{saha2024complexity} investigated the I/O complexity of self-attention, focusing on data transfers between fast GPU on-chip memory and slower high-bandwidth memory. Building on FlashAttention, the authors establish tight lower bounds on I/O complexity and propose an improved algorithm that achieves these bounds across different cache sizes. They also demonstrate that fast matrix multiplication cannot overcome these lower bounds and establish a connection between communication complexity and I/O complexity.

Dao et al. \cite{dao2022flashattention} proposed FlashAttention, an I/O-aware, exact self-attention algorithm that uses tiling to reduce data transfers between GPU high-bandwidth memory (HBM) and on-chip SRAM. Significantly reduces memory usage and improves practical execution speed without approximating attention computation.FlashAttention is an I/O-aware, exact self-attention algorithm that uses tiling to reduce data transfers between GPU high-bandwidth memory (HBM) and on-chip SRAM. Significantly reduces memory usage and improves practical execution speed without approximating attention computation.

Fu et al. \cite{fu2025sliding} introduced SWAT (Sliding Window Attention Training) is an efficient Transformer approach designed to handle long sequences while preserving the standard Transformer architecture. It replaces softmax with sigmoid-based attention and combines ALiBi with RoPE to stabilize training. During inference, sliding-window attention reduces computational complexity from quadratic to linear with respect to sequence length, while maintaining competitive performance on eight commonsense reasoning benchmarks.

Kaplan et al. \cite{kaplan2020scaling} investigated empirical scaling laws for language models, showing that cross-entropy loss follows power-law relationships with model size, dataset size, and training compute. The findings indicate that larger models are more sample-efficient and that optimal compute allocation often favors training larger models on relatively smaller datasets, stopping before full convergence.

Zaheer et al. \cite{zaheer2020big} introduced BigBird, a sparse attention mechanism designed to address the quadratic memory complexity of Transformer models such as BERT. By using sparse attention patterns, BigBird reduces the dependency on sequence length from quadratic to linear, enabling it to process sequences up to eight times longer with similar hardware. The study theoretically demonstrates that BigBird retains important expressive properties of full attention, including universal approximation and Turing completeness. It also highlights the role of global tokens, such as CLS, in capturing information across the entire sequence. Experiments show improved performance on tasks such as question answering and summarization, with additional applications in genomics.

The literature survey concludes that existing techniques have successfully reduced the computational complexity of self-attention, however, these improvements often involve trade-offs in model performance and quality.

\section{Problem Statement}
I propose a simple approach to reduce these interactions and aim to decrease the computational time complexity from $O(n^{\mathsf{2}})$ to $O(n \times logn)$. Since both computational cost and model quality depend on the self-attention mechanism, the goal is to improve efficiency while maintaining output quality.

\section{Research Questions and Answers}
Q1. If we use a binary-search-based approach to reduce self-attention complexity, will the model still capture the full sentence context, or might some contextual information be lost?\\
  The model is designed to capture the complete information of the input sentence. The interaction between the query and the midpoint key $mid$ determines the direction of the subsequent search, either towards the left or the right side of the sequence. If the midpoint corresponds to a content word, the query first interacts with the key at position $(mid-i)$ on the left side and then with the key at position $(mid+i)$ on the right side. Based on the resulting interaction scores, the model selects the direction with the higher score and proceeds towards that side. This process is repeated iteratively until the search reaches the final selected context. The complete procedure is described in algorithmic form in Section VI.\\
Q2. How can the dimensions of the dot-product matrix $(QK^{\mathsf{T}})$ be reduced from $(n^{\mathsf{2}})$ to $O(n \times  logn )$? What specific operations are required to achieve this reduction?\\
  This has already been demonstrated in Section VI, Part B, of the proposed methodology.\\
Q3. What are the limitations of existing methods, apart from compromising model quality? How can we demonstrate that our proposed approach will achieve better model quality or maintain comparable quality without degradation?\\
  I have already explained this in the Motivation and Literature Survey sections.\\
Q4. Will my proposed method benefit all real-world applications, or could it lead to performance degradation in some cases? Can my approach outperform all existing methods?\\
  This is an experimental question. However, according to my hypothesis, the proposed approach will outperform all existing methods.\\
Q5. Researchers argue that increasing the number of Transformer layers is important because deeper models can capture more complex patterns and hierarchical representations, potentially leading to better accuracy. How would my proposed approach affect the number of layers required in a Transformer architecture, and could it maintain or improve model performance with or without increasing the model's depth?\\
This is also an experimental research question. According to my hypothesis, if the proposed approach can effectively capture complex structures and patterns within fewer Transformer layers, there may be no need to increase the model depth. Increasing the number of layers generally requires additional computational resources, increases training time and energy consumption, and consequently contributes to a higher carbon footprint.\\
My proposed approach has the potential to perform better in this direction by improving the efficiency of self-attention, which plays a central role in capturing semantic and syntactic relationships as well as complex patterns in input sequences. The hypothesis is that the proposed approach could capture these relationships effectively with fewer layers, thereby reducing computational resource requirements while maintaining or potentially improving model performance. However, this needs to be validated experimentally.\\
Q6. FlashAttention \cite{dao2022flashattention} reduces memory overhead by minimizing high-bandwidth memory (HBM) reads and writes and avoiding the storage of large intermediate matrices. In standard self-attention, the query–key matrix multiplication produces an $(N \times N)$ attention score matrix. If my proposed approach reduces the time complexity of self-attention, will it also affect the computation involving the Query, Key, and Value matrices? If so, could this reduction in computation also lead to lower memory complexity by reducing the need to store the $(N \times N)$ attention score matrix or other intermediate results?\\
The above questions are intended to guide the experimental investigation of the proposed hypothesis. Based on my hypothesis, the proposed approach is expected to reduce the sizes of both the key and value matrices. Furthermore, instead of generating and loading the conventional $(N \times N)$ intermediate attention matrix into High Bandwidth Memory (HBM), the proposed approach is expected to operate on a reduced $(N \times \log N)$ intermediate matrix. Consequently, this reduction in intermediate matrix size is expected to lower memory requirements and improve memory efficiency.

\section{Proposed Methodology}
My proposed approach is inspired by binary search, which traditionally operates on numerically or alphabetically sorted data. I hypothesize that the syntactic structure of Transformer input sequences can be exploited through a binary-search-inspired attention mechanism. My proposed Binary Attention approach aims to reduce the time complexity from $O(n \times n )$ to $O( n \times \log n)$. It is also expected to reduce space complexity while preserving model performance and avoiding potential performance degradation.
The key motivation is that natural language sentences exhibit grammatical and syntactic structures that influence how tokens relate to one another. Sentence structure contributes to grammatical correctness, fluency, and meaning. Rather than assuming that every token must interact with the entire sequence, we aim to investigate whether syntactic structure can guide the selection of a smaller, more informative context for each token.
The central research question is whether a binary-search-inspired context-selection strategy can identify useful token interactions, reduce unnecessary attention computations, and preserve the contextual information required for accurate predictions.
Unlike conventional binary search, however, natural-language tokens are not inherently sorted according to a simple searchable order. Therefore, the proposed method must establish a principled mechanism for connecting syntactic structure with context selection and demonstrate experimentally that the selected context is sufficient.

Ultimately, my goal is to develop and evaluate a computationally efficient self-attention mechanism that reduces attention computation time while maintaining model quality. The effectiveness of this approach will need to be established through theoretical complexity analysis and empirical comparisons with existing attention mechanisms across appropriate datasets and tasks.

\subsection{Standard Self-Attention Mechanisms \cite{vaswani2017attention}}

\begin{equation}
\mathrm{Attention}(Q,K,V)
=
\operatorname{Softmax}\left(
\frac{QK^{T}}{\sqrt{d_k}}
\right)V
\end{equation}

Let $A_S$ denote the attention output. Then,

\begin{equation}
A_S =
\operatorname{Softmax}\left(
\frac{(XW^q)(XW^k)^T}{\sqrt{d_k}}
\right)(XW^v)
\end{equation}

The scaled dot-product attention matrix, computed as
\begin{equation*}
P = \operatorname{softmax}\left(\frac{QK^T}{\sqrt{d_k}}\right),
\end{equation*}

is used to capture contextual relationships between tokens. However, computing this matrix is computationally expensive, particularly for long input sequences.

Expanding the softmax operation, we obtain

\begin{equation}
A_S =
\left[
\frac{
\exp\left(
\frac{(XW^q)(XW^k)^T}{\sqrt{d_k}}
\right)
}{
\displaystyle\sum_{j=1}^{K}
\exp\left(
\frac{(XW^q)(XW^k)^T}{\sqrt{d_k}}
\right)_j
}
\right](XW^v)
\end{equation}

\begin{equation}
X \in \mathbb{R}^{n \times d_{\text{model}}},
\end{equation}

where X represents the input embedding matrix, n is the sequence length, and ${d_\text{model}}$ is the embedding dimension

The query, key, and value projection matrices are defined as
\begin{equation}
W^q, W^k \in
\mathbb{R}^{d_{\text{model}} \times d_k},\\
W^v \in \mathbb{R}^{d_{\text{model}} \times d_v}
\end{equation}

The query, key, and value representations are computed as
\begin{align}
Q &= XW^q
\in \mathbb{R}^{n \times d_k},\\
K &= XW^k
\in \mathbb{R}^{n \times d_k},\\
V &= XW^v
\in \mathbb{R}^{n \times d_v}.
\end{align}

The matrix dimensions of the query and key multiplication are
\begin{align}
QK^T
&= (XW^k)(XW^k)^T\\
&\in \mathbb{R}^{n \times d_k}
   \mathbb{R}^{d_k \times n}\\
&\in \mathbb{R}^{n \times n}.
\end{align}

Therefore, the attention score matrix contains $n^2$ elements:
\begin{equation}
QK^T \in \mathbb{R}^{n \times n},
\qquad
\text{Number of elements} = n^2.
\end{equation}

The time complexity of self-attention is $O(n^{\mathsf{2}} \times d_v)$ because the dot product between the query and key vectors computes the attention scores between every pair of tokens in the sequence. Thus, each token can attend to every other token, resulting in an $(n \times n)$ attention score matrix with $(n^{\mathsf{2}})$ elements, where $n$ is the sequence length.

\subsection{Binary Attention Approach}

The Binary Attention Approach is a simple and flexible method applicable to both autoregressive (Causal) and bidirectional attention mechanisms. The proposed approach consists of the following steps:

\subsubsection{Step-by-Step Procedure of the Binary Attention Mechanism}
Input: Query matrix $Q$, Key matrix $K$, sequence length $n$, embedding dimension $d_k$, and embedding model dimension $d_{model}$ 

Output: Predicted relevant Key index $j^*$ and its attention score for each Query token.

Procedure:
1. Initialize the search interval $L=1$ and $R=n$
2. Compute the midpoint:\\
   \[
   m=\left\lceil\frac{L+R}{2}\right\rceil
   \]
   3.The Key vectors are computed using the identified midpoint $m$ and its two immediate neighboring positions, $(m-1)$ and $(m+1)$. The corresponding Key representations are obtained by applying the Key weight matrix $(W^K)$ to the input representations at these three positions.\\
   \begin{align}
K_m &= X_m W^K, \\
K_{m+1} &= X_{m+1} W^K, \\
K_{m-1} &= X_{m-1} W^K.
   \end{align}
   
4. For each Query token $q_i$, calculate its interaction scores with the midpoint Key and its immediate neighboring Keys:\\
   \[
   S_i(j)=\frac{q_i k_j^T}{\sqrt{d_k}}
   \]
   where $(j\in\{m-1,m,m+1\}$, subject to sequence boundaries.\\
5. Identify the Key with the highest interaction score.\\
6. Update the search interval:\\
   - Left selection:If $S_i(m-1)$ is highest, update $R=m-2$\\
   - Right selection: If $S_i(m+1)$ is highest, update $L=m+2$\\
   - Midpoint selection: If $S_i(m)$ is highest, evaluate the Keys at $m-2$ and $m+2$, and select the direction with the higher interaction score.\\
7. Repeat the process until the search interval is exhausted or the termination criterion is satisfied.\\
8. Retain the selected Key from each iteration and compare their accumulated candidate scores.\\
9. Predict the Key corresponding to the highest interaction score as the most relevant Key for the given \\
10.Next Step, Value Vector Computation:\\
At each iteration, the midpoint $m$ with the highest Query-Key interaction score is selected. The input representation corresponding to the selected midpoint, denoted by $X_{m_h}$, is then used to compute its corresponding Value vector by applying the Value weight matrix $W^V$.\\
  $V_{m_h} = X_{m_h} W^V$\\
where $(m_h)$ represents the selected midpoint with the highest interaction score.\\
11.Final Step, The selected value representations are used to predict the next token based on the context identified through the iterative selection process.\\

\begin{algorithm}[H]
\small
\caption{Binary Attention Approach}
\label{alg:binary_attention}

\begin{algorithmic}[1]

\Require Query matrix $Q$, input representations of query $X_q$, input representations of key $X_{mid}$, 
sequence length $n$, key dimension $d_k$

\Ensure Relevant Key index $j^*$, attention score,
and selected Value representation

\For{each Query token $q_i$}

    \State Initialize search interval $L=1$ and $R=n$

    \State Initialize candidate set
    $\mathcal{C}_i=\emptyset$

    \While{$L \leq R$}

        \State Compute midpoint:
        \[
        mid=\left\lceil\frac{L+R}{2}\right\rceil
        \]

        \State Compute the Key vectors:
        \[
        K_{mid}=X_{mid} W^K
        \]
        \[
        K_{mid+1}=X_{mid+1}W^K
        \]
        \[
        K_{mid-1}=X_{mid-1}W^K
        \]

        \State Calculate Query-Key interaction scores:
        \[
        S_i(j)=\frac{q_i K_j^T}{\sqrt{d_k}}
        \]
        \[
        j\in\{mid-1,mid,mid+1\}
        \]

        \State Identify the Key with the highest
        interaction score.

        \State Retain the selected Key and its score:
        \[
        \mathcal{C}_i \leftarrow
        \mathcal{C}_i\cup\{(j,S_i(j))\}
        \]

        \If{$S_i(mid-1)$ is highest}

            \State Update $R=mid-2$

        \ElsIf{$S_i(mid+1)$ is highest}

            \State Update $L=mid+2$

        \Else

            \State Evaluate the interaction scores at
            positions $mid-2$ and $mid+2$:
            \[
            S_i(mid-2),\quad S_i(mid+2)
            \]

            \If{$S_i(mid-2)>S_i(mid+2)$}

                \State Update $R=mid-3$

            \Else

                \State Update $L=mid+3$

            \EndIf

        \EndIf

    \EndWhile

    \State Compare the retained candidate scores.

    \State Predict the most relevant Key index:
    \[
    j^*=\underset{j\in\mathcal{C}_i}{\arg\max}
    \;S_i(j)
    \]

    \State Compute the corresponding Value vector:
    \[
    V_{j^*}=X_{j^*}W^V
    \]

    \State Compute the attention score:
    \[
    \beta_i(j^*)=
    \frac{\exp(S_i(j^*))}
    {\sum_{j\in\mathcal{C}_i}\exp(S_i(j))}
    \]

    \State Use the selected Value representations
    for subsequent context representation and
    next-token prediction.

\EndFor

\State \Return $j^*$, $\beta_i(j^*)$, and $V_{j^*}$

\end{algorithmic}
\end{algorithm}

\subsubsection{Time Complexity Analysis}

\begin{equation}
\mathrm{Binary Attention}(Q_B,K_B,V_B)
=
\operatorname{Softmax}\left(
\frac{Q_BK_B^{T}}{\sqrt{d_{kB}}}
\right)V_B
\end{equation}

Let $B_S$ denote the Binary attention Scores. Then,

\begin{equation}
B_S =
\underbrace{
\operatorname{Softmax}\left(
\frac{(X_{QB}W_B^{kB})(X_{KB}W_B^{kB})^T}
{\sqrt{d_{kB}}}
\right)
}_{\text{Contextual Information}}
(X_{VB}W_B^{vB})
\end{equation}

Expanding the softmax operation, we obtain
\begin{equation}
B_S =
\left[
\frac{
\exp\left(
\frac{(X_{QB}W_B^{qB})(X_{KB}W_B^{kB})^T}{\sqrt{d_{kB}}}
\right)
}{
\displaystyle\sum_{j=1}^{K_B}
\exp\left(
\frac{(X_{QB}W_B^{qB})(X_{KB}W_B^{kB})^T}{\sqrt{d_{kB}}}
\right)_j
}
\right](X_{VB}W^{vB})
\end{equation}

\begin{equation}
\begin{aligned}
X_{QB} &\in \mathbb{R}^{n \times d_{\text{model}}},\\
X_{KB},\; X_{VB} &\in \mathbb{R}^{\frac{n}{2^s} \times d_{\text{model}}}.
\end{aligned}
\end{equation}

The query, key, and value projection weight matrices are defined as
\begin{equation}
\begin{aligned}
W_B^{qB} &\in \mathbb{R}^{d_{\text{model}} \times d_{kB}},\\
W_B^{kB} &\in \mathbb{R}^{d_{\text{model}} \times d_{kB}},\\
W_B^{vB} &\in \mathbb{R}^{d_{\text{model}} \times d_{vB}}.
\end{aligned}
\end{equation}

The query, key, and value representations are computed as
\begin{align}
Q_B &= X_{QB}W_B^{qB}
\in \mathbb{R}^{n \times d_{kB}},\\
K_B &= X_{KB}W_B^{kB}
\in \mathbb{R}^{n/{2^s} \times d_{kB}},\\
V_{B} &= X_{VB}W_B^{vB}   
\in \mathbb{R}^{n/{2^s} \times d_{vB}}.
\end{align}

The matrix dimensions of the query and key multiplication are

\begin{align}
Q_B K_B^T
&= (X_{QB}W_B^{kB})(X_{KB}W_B^{kB})^T\\
&\in \mathbb{R}^{n \times d_{kB}}
   \cdot \mathbb{R}^{d_{kB} \times \frac{n}{2^s}}\\
&\in \mathbb{R}^{n \times \frac{n}{2^s}}\\
&\in \mathbb{R}^{n \times \log_2 n}
\end{align}
Therefore, the Binary attention score matrix has $n \times logn$ time complexity. Standard self-attention captures contextual information with $O(n^{\mathsf{2}})$ time and space complexity.

\section{Conclusion}
The proposed approach is simple and flexible. Unlike existing self-attention mechanisms, it does not require additional techniques such as approximation or sparsity-based methods to reduce computational complexity. It is designed to reduce both time and space complexity while requiring fewer computational resources. However, the extent of these improvements and their practical effectiveness remain to be validated through experimental evaluation.

\bibliography{DRC_X}

\end{document}